%% file: iclr2027_conference.tex
\documentclass{article} 
\usepackage{iclr2027_conference,times}

\input{math_commands.tex}

\usepackage{hyperref}
\usepackage{url}
\usepackage{booktabs}
\usepackage{subcaption}
\usepackage{amsmath}
\usepackage{amssymb}
\usepackage{enumitem}
\usepackage{graphicx} 
\usepackage{siunitx}  
\usepackage{wrapfig}
\usepackage{capt-of}
\usepackage{wrapfig}
\newcommand{\method}{FocalRL\xspace}

\usepackage{xcolor}

\usepackage{tcolorbox}
\tcbuselibrary{breakable,skins,listings}

\newtcblisting{promptbox}[1]{
  enhanced,
  breakable,
  listing only,
  title={#1},
  title after break={#1 (continued)},
  fonttitle=\bfseries\normalsize,
  coltitle=black,
  colback=white,
  colbacktitle=black!10,
  colframe=black,
  boxrule=0.8pt,
  titlerule=0.8pt,
  arc=1.5mm,
  left=3mm,right=3mm,
  top=2mm,bottom=2mm,
  before skip=8pt,
  after skip=8pt,
  listing options={
    basicstyle=\rmfamily\footnotesize,
    morekeywords={SYSTEM,USER},
    keywordstyle=\bfseries,
    columns=fullflexible,
    keepspaces=true,
    breaklines=true,
    breakatwhitespace=false,
    breakindent=0pt,
    showstringspaces=false,
    numbers=none,
    aboveskip=0pt,
    belowskip=0pt
  }
}

\title{Focal Credit Assignment for Ultra Long-Horizon Agentic Reinforcement Learning}

\usepackage{xspace}

\author{%
  \textbf{Shengda Fan}$^{1\ast\ddagger}$\quad
  \textbf{Zihao Tang}$^{2\ast}$\quad
  \textbf{Shengze Huang}$^{3}$\quad
  \textbf{Murong Ma}$^{4}$\quad
  \textbf{Haizhen Huang}$^{2}$\\
  \textbf{Weiwei Deng}$^{2}$\quad
  \textbf{Yeyun Gong}$^{2\dagger}$\quad
  \textbf{Jian Jiao}$^{2}$\quad
  \textbf{Yankai Lin}$^{1\dagger}$\\
  $^{1}$Renmin University of China\quad
  $^{2}$Microsoft\\
  $^{3}$Zhejiang University\quad
  $^{4}$National University of Singapore%
}
\usepackage{siunitx}
\usepackage{xcolor}
\newcommand{\chg}[1]{\textcolor{gray}{\scriptsize(#1)}}

\usepackage{booktabs,xcolor,caption}
\providecommand{\chg}[1]{{\scriptsize\textcolor{gray}{(#1)}}}
\providecommand{\method}{FocalRL}
\usepackage{algorithm,algpseudocode,amsmath,amssymb}
\iclrfinalcopy 
\begin{document}

\maketitle

\ificlrfinal
  \begingroup
  \renewcommand{\thefootnote}{\fnsymbol{footnote}}
  \footnotetext[1]{Equal contribution.}
  \footnotetext[2]{Corresponding authors.}
  \footnotetext[3]{Work done while interning at Microsoft.}
  \endgroup
\fi

\begin{abstract}
Training long-horizon large language model (LLM) agents with outcome-based reinforcement learning poses a credit-assignment challenge. GRPO assigns the same trajectory-level advantage to all actions, despite their different contributions to task success.
Through a policy-gradient analysis, we identify two sources of mismatch between this trajectory-level advantage and the ideal action-specific credit: value shifts inherited from preceding history and stochasticity in subsequent interactions.
Empirical analysis further reveals that sharp value changes are concentrated at a small fraction of actions. 
Motivated by these observations, we propose \textbf{\method}, which tackles long-horizon credit assignment through local action repair.
Specifically, an LLM-based locator first identifies consequential errors in failed trajectories and generates rubrics specifying the desired corrections. 
Then, we restore the interaction state before each identified error and sample bounded local continuations, which are evaluated against the repair rubrics.
We combine these rubric-scored local groups with outcome-scored full-trajectory groups for policy optimization, providing targeted supervision that mitigates history value offsets and reduces the influence of downstream stochasticity.
Experimental results show that \method outperforms GRPO and most related methods under same rollout budget on representative agentic search and coding benchmarks, including BrowseComp, GAIA, and SWE-bench Verified.
Notably, our deep research agent built on Qwen3.5-9B achieves \textbf{57.9}\% accuracy on BrowseComp, setting a new state-of-the-art among sub-10B models.
Our code is available at
  \href{https://github.com/microsoft/FocalRL}
  {\nolinkurl{https://github.com/microsoft/FocalRL}}.
\end{abstract}

\input{sections/introduction}

\input{sections/related_work}

\input{sections/method}
\input{sections/experiment}

\input{sections/conclusion}
\input{sections/acknowledgement}

\input{sections/statement}

\bibliography{iclr2027_conference}
\bibliographystyle{iclr2027_conference}

\input{sections/appendix}

\end{document}

%% file: math_commands.tex
\usepackage{amsmath,amsfonts,bm}

\def\eqref#1{equation~\ref{#1}}

\def\1{\bm{1}}

\DeclareMathAlphabet{\mathsfit}{\encodingdefault}{\sfdefault}{m}{sl}
\SetMathAlphabet{\mathsfit}{bold}{\encodingdefault}{\sfdefault}{bx}{n}



%% file: sections/introduction.tex
\begin{figure}[h]
    \centering
    \begin{subfigure}[t]{0.48\linewidth}
        \vspace{0pt}
        \centering
        \includegraphics[width=\linewidth]{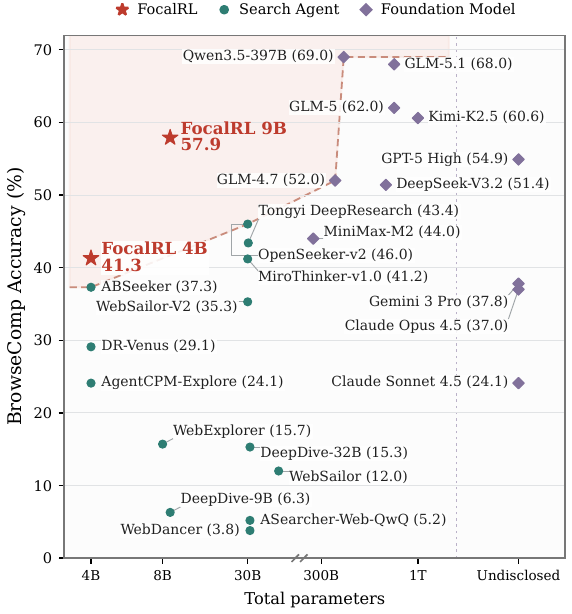}
        \caption{Performance comparison on BrowseComp across models of various scales.}
        \label{fig:browsecomp_scaling}
    \end{subfigure}
    \hfill
    \begin{subfigure}[t]{0.48\linewidth}
        \vspace{0pt}
        \centering
        \includegraphics[width=\linewidth]{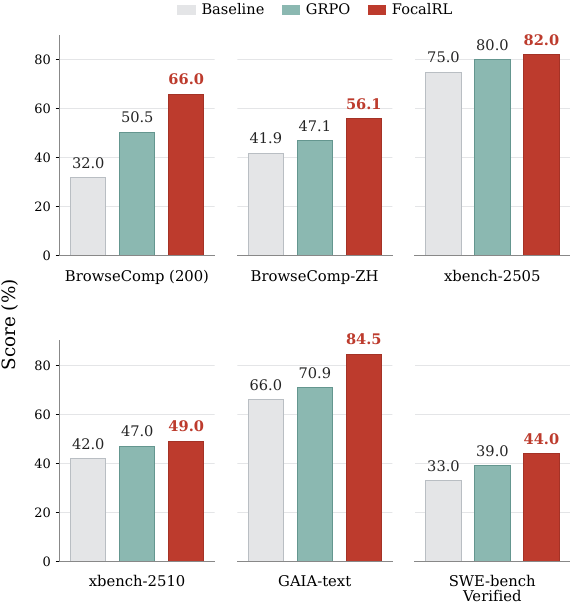}
        \caption{Comparison of \method{} with GRPO.}
        \label{fig:grpo_horizonfold}
    \end{subfigure}
    \caption{
        \textbf{\method{} performance on deep research and software engineering.}
In (b), baselines are SFT-tuned Qwen3.5-9B for deep research and vanilla Qwen3.5-4B for SWE-bench.
    }
    \label{fig:main_results}
\end{figure}

\section{Introduction}
\vspace{-0.5em}
Large language models (LLMs) are increasingly deployed as agents that solve complex tasks through iterative interaction with environments.
Among them, two prominent applications are deep research and software engineering: deep research agents~\citep{openai2025deepresearch, team2025tongyi} iteratively search, synthesize, and verify information from the web, while software-engineering agents~\citep{yang2024sweagent} inspect repositories, execute commands, and test modifications.
As a result, an agent trajectory can span hundreds of interaction turns and accumulate contexts of up to 256K tokens.

However, widely used reinforcement learning algorithms such as Group Relative Policy Optimization (GRPO)~\citep{shao2024deepseekmath, yu2026dapo} rely solely on binary outcome rewards to train such ultra long-horizon agents, resulting in very sparse learning signals.
For one thing, GRPO computes trajectory advantages based on reward differences within each group. In long-horizon tasks, trajectories in the same group often all succeed or all fail, yielding no effective learning signal. For example, when training software engineering agents with standard GRPO, we observed that nearly 30\% of training groups had zero reward variance and thus provided no effective policy gradient signal. 
For another, GRPO assigns the same trajectory-level advantage to hundreds of actions in a trajectory, despite their vastly different contributions to task completion.

\begin{figure}[t]
  \centering
  \begin{minipage}[t]{0.32\linewidth}
      \centering
      \includegraphics[width=\linewidth]{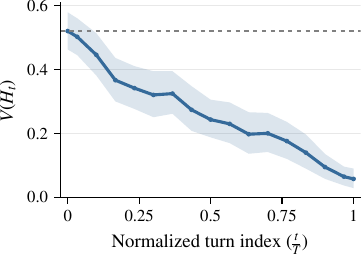}
      \par\small (a) State value
  \end{minipage}\hfill
  \begin{minipage}[t]{0.32\linewidth}
      \centering
      \includegraphics[width=\linewidth]{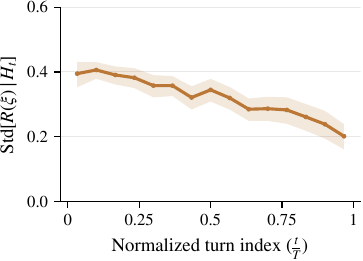}
      \par\small (b) Outcome variability
  \end{minipage}\hfill
  \begin{minipage}[t]{0.32\linewidth}
      \centering
      \includegraphics[width=\linewidth]{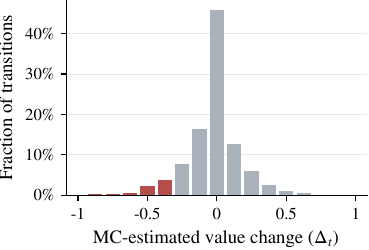}
      \par\small (c) Adjacent value changes
  \end{minipage}

    \caption{
        \textbf{Value analysis of long-horizon agent trajectories.}
        \textbf{(a)} Mean continuation value $V(H_t)$ versus normalized turn index $t/T$. The dashed line indicates the mean initial value $V(H_0)$.
        \textbf{(b)} Within-prefix outcome standard deviation $\text{Std}(R(\xi))$ versus $t/T$.
        \textbf{(c)} Distribution of MC-estimated adjacent value changes $\Delta_t$, with drops of at least $3/8$ highlighted in red.
        Shaded bands indicate 95\% confidence intervals obtained by bootstrapping trajectories.  
    }
  \label{fig:motivation}
\end{figure}

In this work, we revisit this problem from a policy gradient perspective. We decompose GRPO's trajectory-level advantage into three components (Eq.~\ref{eq:credit-decomposition}) : the ideal credit for each action, a history value offset induced by preceding interactions, and rollout noise arising from subsequent interactions. 
%
The latter two terms can cause the trajectory-level advantage to deviate from the ideal action-level credit.
Empirically, mean state values along failed trajectories progressively decline as interactions accumulate (Figure~\ref{fig:motivation}(a)). This suggests that failed trajectories accumulate detrimental context: even a correct action at the current state may receive negative trajectory-level credit due to preceding mistakes. Meanwhile, stochasticity in policy sampling and environment dynamics introduces greater uncertainty over longer horizons. A current correct action may be undermined by subsequent errors, while an erroneous one may be rescued by later corrections. Consequently, earlier states exhibit greater outcome variance (Figure~\ref{fig:motivation}(b)).
\textbf{As the credit-assignment horizon grows, the outcome rewards provide increasingly sparse supervision and obscure the contributions of individual actions}.
Furthermore, Figure~\ref{fig:motivation}(c) shows that \textbf{the credit of actions are highly uneven}: most actions induce little change in value, while substantial value drops are concentrated among a small number of decisions.
Therefore, long-horizon agentic RL requires precise credit assignment at consequential decisions without costly stepwise value estimation. 
Existing approaches incur expensive stepwise rollouts~\citep{DBLP:conf/icml/KazemnejadAPSRC25, yu2025gpo}, rely on repeated states that are scarce in realistic agent trajectories~\citep{feng2026group,he2026hierarchy}, or select branching points heuristically while retaining terminal rewards~\citep{dong2026agentic,ji2026tree}, leaving this need insufficiently addressed.

To this end, we propose \textbf{\method{}}, which focuses policy optimization on pivotal decision points.
The key idea is to diagnose the errors underlying substantial value drops and use these diagnoses to guide targeted policy optimization.
Specifically, we build local rollout groups at these decision points, combining bounded continuations with targeted rewards to train the policy to correct the diagnosed errors.
This leads to three components. 
\textbf{Where to intervene.} To avoid massive Monte Carlo rollouts, we use an LLM-based locator to identify a consequential error and generate a repair rubric. The identified error determines the intervention point, while the rubric specifies the local repair objective.
\textbf{How to rollout.} We restore the context before the identified error and sample an additional local group, with each continuation limited to several turns. 
In this way, using a shared history mitigates history-dependent value offsets in group-relative comparison, while limiting continuation length shortens the evaluation horizon to reduce rollout noise.
\textbf{How to evaluate.} Since local continuations usually end before task completion, we evaluate them against repair rubrics instead of requiring the final answer. The resulting reward measures whether the agent avoids the diagnosed error and takes a valid correction, providing verifiable and targeted supervision for local rollout.
 Finally, we perform GRPO updates using both full rollout groups with terminal outcome rewards and local rollout groups with rubric-based rewards.
 
%
We implement \method on top of Miles~\citep{chen2026miles} with fully asynchronous RL~\citep{fu2026areal}.
We conduct extensive experiments on realistic long-horizon agent tasks, including deep research and software engineering.
Experimental results show that \method consistently outperforms standard GRPO on five deep research and two software engineering benchmarks, even trained with fewer tokens.
Notably, \method{}-9B achieves \textbf{57.9}\% accuracy on BrowseComp, establishing a new SOTA for sub-10B {policy} models and narrowing the gap to leading foundation models.

Our main contributions are summarized as follows:
\begin{itemize}[topsep=1pt, partopsep=1pt, itemsep=-1pt, leftmargin=10pt]
\item We identify two sources of credit-assignment noise in long-horizon GRPO and motivate policy optimization over shorter reward horizons
\item We propose \method{}, which constructs local rollout groups at pivotal decision points and scores bounded continuations against repair rubrics to guide targeted policy optimization.
\item We evaluate on five representative deep research and two software engineering benchmarks, demonstrating the effectiveness of  \method{}.
\end{itemize}

%% file: sections/related_work.tex
\section{Related Work}

\paragraph{LLM Agents.}
With advances in reasoning and tool use, LLMs have moved beyond text generation~\citep{radford2019language, 2020t5} to engage in interactive decision-making in real-world.
Representative applications include deep research~\citep{openai2025deepresearch}, software engineering~\citep{yang2024sweagent, wang2025openhands}, workflow automation~\citep{fan2025workflowllm, fan2026generalizing}, and embodied household tasks~\citep{li2024embodied}.
ReAct~\citep{yao2022react} provides a standard interaction paradigm for these applications, interleaving explicit reasoning with actions and incorporating subsequent observations into the context linearly.
However, the context grows as interaction proceeds, making optimization over the full trajectory increasingly challenging.
To address this challenge, we propose \method{}, which identifies consequential actions and performs local optimization at these critical points to improve long-horizon task performance.

\paragraph{Reinforcement Learning for LLMs.}
Following DeepSeek-R1~\citep{guo2025deepseek}, GRPO~\citep{shao2024deepseekmath} has emerged as an important approach to LLM post-training.
However, outcome-supervised GRPO broadcasts the same trajectory-level advantage to every generated token, resulting in coarse credit assignment.
VinePPO~\citep{DBLP:conf/icml/KazemnejadAPSRC25}, GPO~\citep{yu2025gpo} and PivotRL~\citep{yi2026pivotrl} use Monte Carlo rollouts to estimate value of every step, making their sampling costs computationally prohibitive for online agentic RL.
Our method instead uses LLM-based error localization and bounded local rollouts, incurring modest additional overhead.
Alternatively, process reward models (PRMs) provide step-level supervision~\citep{lightman2024let, ye2026deltattg, fan2026inducing, fan2026agentprocessbench}, but remain susceptible to reward hacking~\citep{cheng2025stop}.
To address this concern, we construct verifiable local subproblems with explicit rubrics.
GiGPO~\citep{feng2026group} and HGPO~\citep{he2026hierarchy} introduce step-level advantages by grouping intermediate steps that share the same state.
Nevertheless, these methods depend on repeated states across trajectories, which are very scarce in complex agent environments.
Another line of work, including Tree-GRPO~\citep{ji2026tree}, TreeRL~\citep{hou-etal-2025-treerl}, and ARPO~\citep{dong2026agentic} instead explicitly sample continuations from intermediate states to build groups.
However, each continuation is still evaluated by its terminal outcome, conflating local credit with latter actions.
Moreover, their random- or entropy-based branching methods prioritize exploration rather than credit critical actions.
In contrast, \method{} explicitly localizes errors and provides more targeted and denser supervision signals.

%% file: sections/method.tex
\section{\method}

\subsection{Preliminaries}

\paragraph{Agent Interaction.}
We adopt the widely used ReAct framework~\citep{yao2023react}.
At each turn $t=0,\ldots,T-1$, the agent conditions on the interaction history
$H_t=(x,(\tau_i,a_i,o_i)_{i=0}^{t-1})$
and generates a thought $\tau_t$ and an action $a_t$ according to
$(\tau_t,a_t)\sim\pi_\theta(\cdot\mid H_t)$, with $H_0=(x)$.
The environment then returns an observation $o_t$.
This interaction produces a trajectory
$\xi=(\tau_t,a_t,o_t)_{t=0}^{T-1}$,
which receives a terminal outcome reward $R(\xi)$.

\paragraph{Outcome-Based GRPO.}
For each input $x$, GRPO samples a group of $G$ trajectories
$\{\xi_i\}_{i=1}^{G}$ using the rollout policy
$\pi_{\theta}$.
The terminal rewards are normalized within the group to obtain
a relative advantage for each trajectory:
\begin{equation}\label{grpo}
    A_i = R(\xi_i)-\mu_R,
\end{equation}
where $\mu_R = \frac{1}{G}\sum_{j=1}^{G}R(\xi_j)$ denotes the mean group rewards.
Following DeepSeek-v3.2~\citep{liu2025deepseek}, we omit normalization by the group standard deviation.
The same trajectory-level advantage $A_i$ is then broadcasted to
all policy-generated tokens in $\xi_i$ and used in RL.

\subsection{Motivation}
\label{sec:motivation}
In this section, we analyze the credit noise of outcome-based GRPO from a policy-gradient perspective.
Given an interaction history $H_t$ and the agent decision $(\tau_t,a_t)$ we define its value as
$Q_\theta(H_t,\tau_t,a_t)
    =
    \mathbb{E}_{\pi_\theta}
    \left[
        R(\xi)
        \mid
        H_t,\tau_t,a_t
    \right]$,
where the expectation is taken over future actions and tool responses. Similarly, we define the state value as $V_\theta(H_t):=
\mathbb{E}_{\pi_\theta}
\left[
R(\xi)
\mid
H_t
\right]$.
Since $\mu_R$ unbiasedly estimates $V_\theta(H_0)$, we can decompose the advantage $A_i$ as following:
\begin{equation}
\begin{aligned}
A_i
&= R(\xi_i)-\mu_R
\approx R(\xi_i)-V_\theta(H_0) \\
&=
\underbrace{Q_\theta(H_t,\tau_t,a_t)-V_\theta(H_t)}_{\text{action-specific credit}}
+
\underbrace{V_\theta(H_t)-V_\theta(H_0)}_{\text{history offset}}
+
\underbrace{R(\xi_i)-Q_\theta(H_t,\tau_t,a_t)}_{\text{rollout noise}}.
\end{aligned}
\label{eq:credit-decomposition}
\end{equation}

Among the three terms, \textbf{the first} represents the action-specific advantage, which quantifies the current action's expected improvement over $V_\theta(H_t)$. Appendix~\ref{sec:policy_gradient} explains why this term serves as the ideal action-specific credit.
\textbf{The second term} reflects the value offset induced by interactions preceding step $t$. For example, accumulated errors may make $V_\theta(H_t)$ substantially lower than the initial value $V_\theta(H_0)$. The action at $t$ may improve the current situation, with $Q_\theta(H_t,\tau_t,a_t)>V_\theta(H_t)$, and thus have positive action-specific advantage. Nevertheless, the trajectory may still fail due to earlier errors and the correct action to be discouraged.
\textbf{The third term} is the deviation of the sampled reward from its expectation, reflecting randomness arising from subsequent policy sampling and environment uncertainty. For example, even an correct action may be followed by incorrect reasoning, overlooked evidence, or temporary tool failures. These events can cause the trajectory to fail, again assigning negative credit to the earlier beneficial action.

To quantify the magnitudes of the history offset and rollout noise, we analyze 14,664 Monte Carlo continuations across 1,833 prefixes from 100 failed trajectories, using eight continuations per prefix. 
From Figure~\ref{fig:motivation}, we draw three observations.
\begin{itemize}[topsep=1pt, partopsep=1pt, itemsep=-1pt, leftmargin=10pt]
\item \textbf{Failed trajectories exhibit substantial history offsets.} As shown in Figure~\ref{fig:motivation}(a), mean state value declines as the normalized turn index increases. Thus, on average, the agent is less likely to succeed when continuing from later histories than when starting from the initial input alone.

\item \textbf{Earlier prefixes exhibit greater outcome variability.} As shown in Figure~\ref{fig:motivation}(b), the within-prefix standard deviation of outcome rewards generally decreases as the normalized turn index increases, indicating greater uncertainty in outcomes when continuing from earlier prefixes.

\item \textbf{Value changes by actions are unevenly distributed.} As shown in Figure~\ref{fig:motivation}(c): most actions induce small value changes, whereas a small fraction exhibits substantial value drops.
\end{itemize}

\subsection{Methodology}\label{sec:method}
\begin{figure}
    \centering
    \includegraphics[width=1\linewidth]{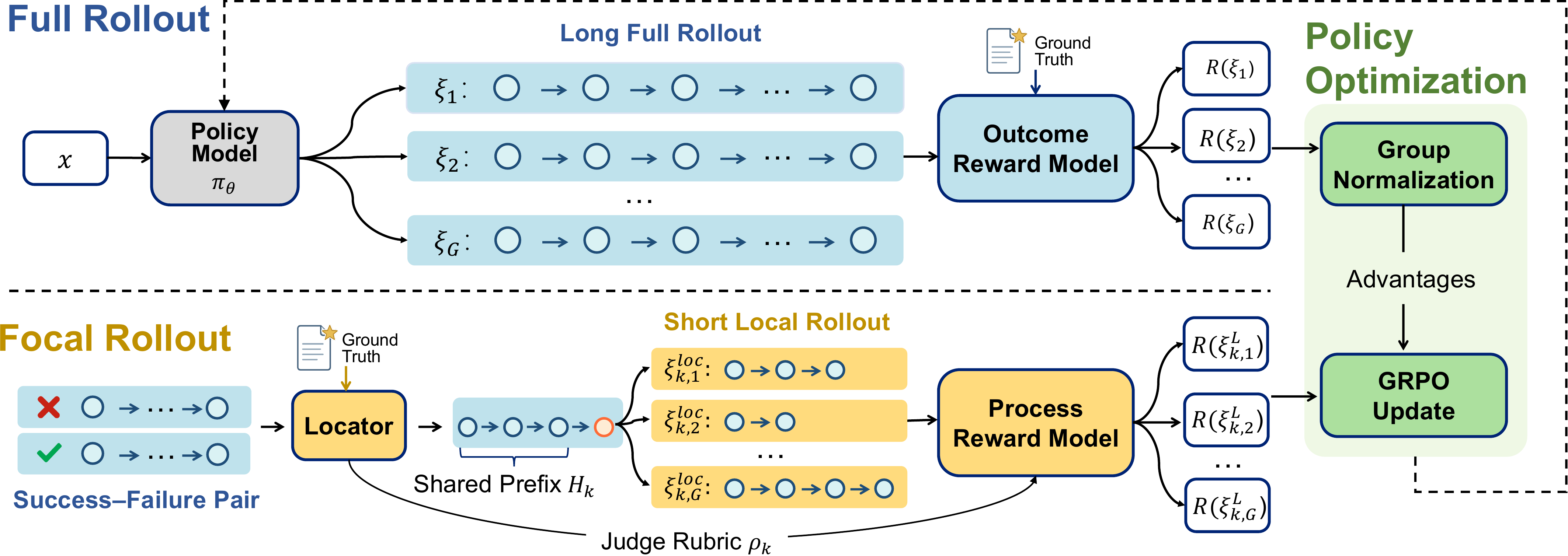}
    \caption{\textbf{Illustration of the \method framework.} Upper left: long full rollouts evaluated by final-answer. Lower left: pivotal error identification and focal rollouts evaluated by local correction. Right: full and focal rollout rewards are separately group normalized for policy updates.}
    \label{fig:main}
\end{figure}

We propose \method{} to improve credit assignment at pivotal steps in ultra-long-horizon agentic RL, thereby enhancing overall model performance. Figure~\ref{fig:main} and Algorithm~\ref{alg:focalrl} provide an overview of the framework.
We first describe how to construct contexts around steps critical to task success. We then introduce bounded local rollouts for targeted optimization. Finally, we present a method for evaluating the resulting short trajectories without a final answer.


\paragraph{Locating Consequential States}
For each input $x$, we first sample a group of $G$ complete trajectories $\{\xi_i\}_{i=1}^{G}$ from the policy $\pi_\theta$. These trajectories provide both the standard outcome-based training signal and the context for constructing local rollouts.

We seek to identify consequential states associated with sharp drops in value. Directly locating such states through value estimation would require multiple Monte Carlo rollouts from every intermediate state, which is prohibitively expensive during online RL. 
We therefore approximate this procedure with an LLM-based locator $\operatorname{Loc}$. For each unsuccessful trajectory $\xi_i$, $\operatorname{Loc}$ additionally takes the task $x$, the ground-truth answer $y$, and a possibly truncated successful reference trajectory $\xi^{+}$ as input:
\begin{equation}
    (k, \rho_k)
    = \operatorname{Loc}\left(x, \xi_i, y, \xi^{+}\right),
    \label{eq:consequential-state-localization}
\end{equation}
where $k$ is the pivot index identifying the detrimental action $(\tau_k,a_k)$, and $\rho_k$ is a repair rubric specifying the desired correction. 
Note that we provide ground-truth answers and successful reference trajectories to facilitate error localization and reduce reliance on the locator's inherent ability.
Both are already used to provide supervision signals during RLVR training; \method{} uses them at a finer granularity, without requiring either at test time.
{We draw the successful reference from the same online rollout group.
Groups with no successful trajectory are excluded from focal rollout.}



\paragraph{Bounded Local Rollout.}
Then, we restore the context to $H_k$, i.e., the history before the detrimental action, and treat it as the new starting point for focal rollout.
The original trajectory prefix up to $H_k$ is only retained as context, while optimization is performed over the newly generated continuation.
We sample an additional group of $G$ local trajectories from $H_k$,
\begin{equation}
    \left\{
        \xi^{\mathrm{loc}}_{k,j}
    \right\}_{j=1}^{G}
    \sim
    \pi_\theta(\cdot\mid H_k),
\end{equation}
where each local trajectory contains at most $L$ interaction turns and terminates earlier if the agent reaches a terminal state. 
Intuitively, $L$ should allow local decisions to yield observable progress. Overly long horizons may include actions unrelated to the identified error, thereby confounding credit assignment, while overly short ones may end before the agent can reach a conclusion.

\paragraph{Optimizing with Global and Focal Optimization}
We collect full and local rollout groups at a controlled ratio, compute advantages separately within each group, and combine them for policy optimization. We average the loss over tokens, so full and local rollouts are weighted in proportion to their number of training tokens.
For full rollouts, we follow the standard RLVR formulation and assign rewards based on task-specific outcomes, such as answer correctness in deep research and test-case results in software engineering. Local rollouts, however, may reach the horizon limit $L$ before completing the task, leaving the final outcome unavailable. We therefore adopt rubric-based evaluation to reward local error correction and alleviate reward hacking.
Specifically, for each local rollout $\xi^{\mathrm{loc}}_{k,j}$, an LLM is prompted as a process reward model (PRM) to evaluate the continuation against the repair rubric $\rho_k$, which specifies two criteria: \textit{avoid error} and \textit{redirect}. We define the local reward as
\begin{equation}
R\!\left(\xi^{\mathrm{loc}}_{k,j}\right)
=
\begin{cases}
0, & \text{if \textit{avoid error} is not satisfied},\\
\frac{1}{2}, & \text{if only \textit{avoid error} is satisfied},\\
1, & \text{if both criteria are satisfied}.
\end{cases}
\label{eq:local-reward}
\end{equation}
Here, \textit{avoid error} requires the continuation to stop relying on the identified error, while \textit{redirect} requires a valid corrective action toward the desired repair. 
Although the rubric may still be subjective or not objectively verifiable, we do not filter out data from focal rollout.

\subsection{Discussion: Why localization helps}\label{sec:discussion}
Motivated by the observations in Section~\ref{sec:motivation}, \method{} improves credit assignment in three ways:

\begin{itemize}[topsep=1pt, partopsep=1pt, itemsep=-1pt, leftmargin=10pt]

\item \textbf{Shared context for local credit assignment.} Local rollouts start from the same history $H_k$, which serves as shared context and is excluded from the RL loss. Therefore, the history-offset before $k$ is zero and accumulates only over subsequent local steps. 
\item \textbf{Shorter reward horizons.} Evaluating short local rollouts reduces randomness from long-horizon interactions and provides denser credit signals.
\item \textbf{Targeted supervision at consequential decisions.} Local rollouts are initialized at the pivot state and rewarded based on whether they correct the identified error, yielding targeted supervision.

\end{itemize}

Note that the local reward is a surrogate for task success. Its effectiveness depends on accurate error localization and alignment with the task objective. We analyze these dependencies in Section~\ref{sec:mechanism_analysis}.

%% file: sections/experiment.tex
\section{Experiments}\label{sec:exp}

\subsection{Experimental Setup}\label{exp:setup}

\paragraph{Benchmarks.}
We evaluate \method on two representative long-horizon agentic settings: deep research and software engineering.
For deep research, we use five challenging benchmarks: BrowseComp~\citep{wei2025browsecomp}, BrowseComp-ZH~\citep{zhou2025browsecompzh}, xbench-2505~\citep{chen2025xbench}, xbench-2510, and GAIA (Text-Only)~\citep{mialon2024gaia}.
For software engineering, we evaluate on SWE-bench Verified~\citep{jimenez2024swebench} and SWE-bench Lite.
Details of used environments, prompts and baselines are listed in Appendix~\ref{sec:enviroment}, Appendix~\ref{sec:prompt_design} and Appendix~\ref{sec:baselines}, respectively.

\paragraph{Training Details.}
We use Qwen3.5-4B and Qwen3.5-9B~\citep{qwen3.5} as backbones, both in thinking mode.
For deep research agents, we first perform SFT on 12K trajectories generated by Qwen3.5-397B-A17B for 3 epochs, using a learning rate of $10^{-5}$ and a batch size of 128.
Each RL batch includes 16 tasks for full rollouts and 48 tasks for local rollouts, with 8 rollouts per task and a maximum of 5 turns per local rollout. We RL deep research agents for 80 steps.
For SWE agents, we only  RL with 40 steps without SFT. Each batch includes 16 tasks for full rollouts and 32 tasks for local rollouts, with 8 rollouts per task and up to 20 turns per local rollout.
For RL, we use a learning rate of $10^{-6}$, and a maximum length of 256K tokens.
We use GPT-5.6-Sol as the default locator and PRM, and Qwen3.5-9B for ablation.
For deep research agents, we construct our training data from OpenSeeker~\citep{du2026openseeker}, RedSearcher~\citep{chu2026redsearcher}, WebDancer~\citep{wu2026webdancer} and DeepDive~\citep{lu2025deepdive}.
For SWE agents, we select SWE-Smith~\citep{yang2025swesmith} as the RL training data.
%

\begin{table}[t]
\centering
\caption{
\textbf{Performance comparison across five deep research benchmarks.}
Within each model category, \textbf{bold} and \underline{underlined} scores indicate the best and second-best results on each benchmark, respectively. ``--'' indicates that the result is not reported.
\rlap{\textsuperscript{*}} denotes results obtained using the discard-all strategy, which are not directly comparable to results obtained using only one rollout per task.
}
\label{tab:main-results}
\resizebox{\linewidth}{!}{%

\begin{tabular}{@{}lc*{5}{S[table-format=2.1,table-number-alignment=center]}@{}}

\toprule

\textbf{Model}
& \textbf{Param}
& \multicolumn{1}{c}{\textbf{BrowseComp}}
& \multicolumn{1}{c}{\textbf{BrowseComp-ZH}}
& \multicolumn{1}{c}{\textbf{xbench-2505}}
& \multicolumn{1}{c}{\textbf{xbench-2510}}
& \multicolumn{1}{c}{\textbf{GAIA-text}} \\

\midrule

\multicolumn{7}{c}{
\emph{\textbf{Foundation Models with Tools}}
} \\
\midrule
GPT-5 High
& --
& 54.9
& 65.0
& \underline{77.8}
& {\bfseries 75.0}
& {\bfseries 76.4} \\
Gemini-3-Pro
& --
& \multicolumn{1}{c}{37.8}
& 66.8
& \multicolumn{1}{c}{--}
& 53.0
& \multicolumn{1}{c}{--} \\

DeepSeek-V3.2
& 671B-A37B
& \multicolumn{1}{c}{51.4}
& 65.0
& {\bfseries 78.0}
& \underline{55.7}
& \underline{75.1} \\
GLM-5
& 744B-A40B
& \underline{62.0}
& \textbf{72.7}
& \multicolumn{1}{c}{--}
& \multicolumn{1}{c}{--}
& \multicolumn{1}{c}{--} \\

Qwen3.5-397B
& 397B-A17B
& \textbf{69.0}
& \underline{70.3}
& \multicolumn{1}{c}{--}
& \multicolumn{1}{c}{--}
& \multicolumn{1}{c}{--} \\

\midrule
\multicolumn{7}{c}{
    \emph{\textbf{Search Agent (30B)}}
} \\
\midrule

MiroThinker-1.7-mini
& 30B-A3B
& {67.9}\rlap{\textsuperscript{*}}
& {72.3}\rlap{\textsuperscript{*}}
& \multicolumn{1}{c}{--}
& {\bfseries 57.2}
& {\bfseries 80.3} \\


RedSearcher
& 30B-A3B
& 42.1
& \underline{49.8}
& \multicolumn{1}{c}{--}
& \multicolumn{1}{c}{--}
& \underline{80.1} \\

Tongyi-DeepResearch
& 30B-A3B
& \underline{43.4}
& 46.7
& \underline{75.0}
& \underline{55.0}
& 70.9 \\


OpenSeeker-v2
& 30B-A3B
& {\bfseries 46.0}
& {\bfseries 58.1}
& {\bfseries 78.0}
& \multicolumn{1}{c}{--}
& \multicolumn{1}{c}{--} \\
\midrule
\multicolumn{7}{c}{
    \emph{\textbf{Search Agent (4B)}}
} \\
\midrule

DR-Venus
& 4B
& 29.1
& 37.7
& 74.7
& 40.7
& 64.4 \\

AgentCPM-Explore
& 4B
& 24.1
& 29.1
& 70.0
& 34.0
& 63.9 \\

ABSeeker
& 4B
& \underline{37.3}
& \underline{39.1}
& \underline{77.0}
& \underline{46.0}
& \underline{81.6} \\


\method (Ours)
& 4B
& {\bfseries 41.3}
& {\bfseries 46.1}
& {\bfseries 78.0}
& {\bfseries 48.0}
& {\bfseries 82.5} \\

\midrule
\multicolumn{7}{c}{
    \emph{\textbf{Search Agent (8B - 9B)}}
} \\
\midrule

WebExplorer-8B-RL
& 8B
& 15.7
& 32.0
& 53.7
& \underline{23.0}
& 50.0 \\

Marco-DeepResearch-8B
& 8B
& {31.4}\rlap{\textsuperscript{*}}
& {47.1}\rlap{\textsuperscript{*}}
& {82.0}\rlap{\textsuperscript{*}}
& {42.0}\rlap{\textsuperscript{*}}
& {69.9}\rlap{\textsuperscript{*}} \\

MiroThinker-v1.0-8B
& 8B
& \underline{31.1}
& \underline{40.2}
& \underline{60.6}
& \multicolumn{1}{c}{--}
& \underline{66.4} \\

\method (Ours)
& 9B
& {\bfseries 57.9}
& {\bfseries 56.1}
& {\bfseries 82.0}
& {\bfseries 49.0}
& {\bfseries 84.5} \\

\bottomrule
\end{tabular}}
\end{table}

\subsection{Main Results}

\paragraph{Deep Research.}
Table~\ref{tab:main-results} compares \method{} with foundation models and state-of-the-art search agents across five challenging deep-research benchmarks.
\textbf{First}, \method-4B achieves the strongest performance among 4B search agents across all five benchmarks. It consistently outperforms competitive deep-research agents, including DR-Venus, AgentCPM-Explore and ABSeeker.
Notably, on the extremely complex BrowseComp and BrowseComp-ZH benchmarks, which require sophisticated multi-step reasoning and information synthesis, \method-4B achieves scores of 41.3 and 46.1, respectively.
\textbf{Second}, scaling the backbone to 9B yields further improvements.
\method-9B achieves a score of 57.9 on BrowseComp, outperforming established 30B-scale deep research agents, including Tongyi-DeepResearch, OpenSeeker-v2, and RedSearcher, while narrowing the gap to MiroThinker-1.7-mini.
{Under the same evaluation setup, the Qwen3.5-9B GRPO baseline
scores 43.5\% on the full BrowseComp benchmark, giving \method-9B
a 14.4-point advantage. }
These results demonstrate that \method{} generalizes effectively across model scales.
\textbf{Third}, all RL training data used by \method{} are publicly available, showing that its gains are achieved not by more complex questions but by the denser and targeted training signals.

\noindent
\begin{minipage}[t]{0.54\linewidth}
    \vspace{0pt}
    \textbf{Software Engineering.}
    Table~\ref{tab:swe_results} reports results on two established software engineering benchmarks. \method{} outperforms outcome-based GRPO on both
    SWE-bench Verified and SWE-bench Lite, improving the resolved
    rate by 5.0 and 6.4 percentage points, respectively. 
These results demonstrate the generalizability and effectiveness of \method{}.
\end{minipage}\hfill
\begin{minipage}[t]{0.43\linewidth}
\vspace{0pt}
\captionsetup{font=footnotesize,skip=5pt}
\captionof{table}{\textbf{Software engineering results with Qwen3.5-4B.}}
\label{tab:swe_results}
\centering
\scriptsize
\renewcommand{\arraystretch}{1.08}
\setlength{\tabcolsep}{2pt}
\begin{tabular*}{\linewidth}{@{\extracolsep{\fill}}l
    r@{\extracolsep{0pt}\,}l
    @{\extracolsep{\fill}}r@{\extracolsep{0pt}\,}l@{}}
    \toprule
    \textbf{Training}
    & \multicolumn{2}{c}{\textbf{SWE-bench Verified}}
    & \multicolumn{2}{c@{}}{\textbf{SWE-bench Lite}} \\
    \midrule
    Base
    & 33.0 &
    & 27.3 & \\
    \ \   + GRPO
    & \underline{39.0} & \chg{+6.0}
    & \underline{31.3} & \chg{+4.0} \\
    \ \   + \method{}
    & \textbf{44.0} & \chg{+11.0}
    & \textbf{37.7} & \chg{+10.4} \\
    \bottomrule
\end{tabular*}
\end{minipage}
\par



\subsection{Comparison of Credit Assignment Methods}
\label{sec：comparison}
\begin{figure}[t]
    \centering
    \includegraphics[width=1\linewidth]{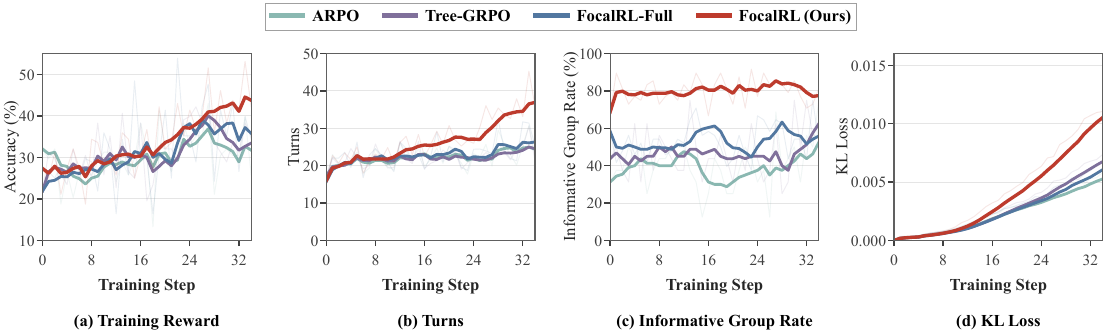}
    \caption{
    \textbf{Comparison of credit assignment methods.}
    ARPO uses entropy-based branching,
    while Tree-GRPO branches points randomly.
    \method{}-Full uses the same localization procedure as
    \method{} but generates continuations until termination.
    All three baselines train using outcome rewards.
}
    \label{fig:credit_assignment}
\end{figure}

We compare \method{} with alternative credit assignment methods, excluding stepwise value estimators due to prohibitive sampling and runtime costs, and repeated-state methods due to the limited state overlap observed in ultra-long trajectories.
We therefore evaluate \method{}-4B against Tree-GRPO and ARPO on deep research tasks.
We also include \method{}-Full, which uses the same localization procedure but rolls out to task termination and trains with outcome rewards.
All methods start from the same checkpoint with approximately matched token budgets for additional rollouts. Figure~\ref{fig:credit_assignment} highlights three key observations:
\begin{itemize}[topsep=1pt, partopsep=1pt, itemsep=-1pt, leftmargin=10pt]
\item \textbf{\method{} has stronger performance.}
As shown in Figure~\ref{fig:credit_assignment}(a),
the four methods exhibit comparable performance early in training, but \method{} increasingly outperforms the other three baselines as training progresses. Over the final ten training steps, \method{} achieves a mean accuracy of 42.9\%, exceeding Tree-GRPO, ARPO, and FocalRL-Full by 7.6, 10.6, and 6.6 pp, respectively.
Meanwhile, we can see that \method{}-Full beats Tree-GRPO and ARPO, demonstrating contrasting continuations including consequential steps are more beneficial.

\item \textbf{\method{} incentivizes sustained exploration.} Although all four methods learn longer interaction trajectories during RL (Figure~\ref{fig:credit_assignment}(b)), the increase is more pronounced for \method{}. 
Together with its higher outcome rewards (Figure~\ref{fig:credit_assignment}(a)) and KL loss (Figure~\ref{fig:credit_assignment}(d)), this suggests that \method{} more effectively encourages exploration. 

\item \textbf{Error localization and local reward improve training-sample utilization.} 
As shown in Figure~\ref{fig:credit_assignment}(c), \method{}-Full achieves a higher informative-group rate than Tree-GRPO and ARPO.
This is consistent with error-aware localization selecting more recoverable branching points, reducing accumulated errors.
With short-horizon rollouts and local process rewards, \method{} further increases this rate by preserving local progress signals despite downstream failures.

\end{itemize}


\begin{table}[t]
\centering
\small
\caption{\textbf{{Training comparisons and ablations} with
Qwen3.5-9B as the policy model}. BrowseComp results use the first
200 questions to reduce evaluation cost.
{\method{} uses Qwen3.5-9B for both the locator and the PRM,
and \method{}$^\dagger$ uses GPT-5.6-Sol for both.
The random baseline uses the same rubric-generation procedure,
GPT-5.6-Sol PRM, and local rollout horizon as \method{}$^\dagger$,
with the intervention turn sampled at random.}
Changes are relative to the base model.}
\label{tab:training_ablation}
\resizebox{\linewidth}{!}{
\begin{tabular}{lccccc}
\toprule
\textbf{Model}
& \textbf{BrowseComp} (200)
& \textbf{BrowseComp-ZH}
& \textbf{xbench-2505}
& \textbf{xbench-2510}
& \textbf{GAIA-text} \\
\midrule
Qwen3.5-9B
& 29.5 & 35.6 & 72.0 & 41.0 & 52.4 \\
\quad + SFT
& 32.0\rlap{\hspace{0.2em}\chg{+2.5}}
& 41.9\rlap{\hspace{0.2em}\chg{+6.3}}
& 75.0\rlap{\hspace{0.2em}\chg{+3.0}}
& 42.0\rlap{\hspace{0.2em}\chg{+1.0}}
& 66.0\rlap{\hspace{0.2em}\chg{+13.6}} \\
\quad + SFT + GRPO
& 50.5\rlap{\hspace{0.2em}\chg{+21.0}}
& 47.1\rlap{\hspace{0.2em}\chg{+11.5}}
& 80.0\rlap{\hspace{0.2em}\chg{+8.0}}
& 47.0\rlap{\hspace{0.2em}\chg{+6.0}}
& 70.9\rlap{\hspace{0.2em}\chg{+18.5}} \\

\quad {+ SFT + Tree-GRPO}
& {51.0}\rlap{\hspace{0.2em}\chg{+21.5}}
& {50.2}\rlap{\hspace{0.2em}\chg{+14.6}}
& {\textbf{82.0}}\rlap{\hspace{0.2em}\chg{+10.0}}
& {48.0}\rlap{\hspace{0.2em}\chg{+7.0}}
& {68.9}\rlap{\hspace{0.2em}\chg{+16.5}} \\
\quad {+ SFT + ARPO}
& {43.0}\rlap{\hspace{0.2em}\chg{+13.5}}
& {47.8}\rlap{\hspace{0.2em}\chg{+12.2}}
& {79.0}\rlap{\hspace{0.2em}\chg{+7.0}}
& {42.0}\rlap{\hspace{0.2em}\chg{+1.0}}
& {70.9}\rlap{\hspace{0.2em}\chg{+18.5}} \\
\quad {+ SFT + Random + rubric}
& {52.0}\rlap{\hspace{0.2em}\chg{+22.5}}
& {49.8}\rlap{\hspace{0.2em}\chg{+14.2}}
& {79.0}\rlap{\hspace{0.2em}\chg{+7.0}}
& {46.0}\rlap{\hspace{0.2em}\chg{+5.0}}
& {73.8}\rlap{\hspace{0.2em}\chg{+21.4}} \\

\quad + SFT + \method{}
& \underline{58.5}\rlap{\hspace{0.2em}\chg{+29.0}}
& \underline{54.0}\rlap{\hspace{0.2em}\chg{+18.4}}
& \underline{81.0}\rlap{\hspace{0.2em}\chg{+9.0}}
& \textbf{51.0}\rlap{\hspace{0.2em}\chg{+10.0}}
& \underline{74.8}\rlap{\hspace{0.2em}\chg{+22.4}} \\
\quad + SFT + \method{}$^\dagger$
& \textbf{66.0}\rlap{\hspace{0.2em}\chg{+36.5}}
& \textbf{56.1}\rlap{\hspace{0.2em}\chg{+20.5}}
& \textbf{82.0}\rlap{\hspace{0.2em}\chg{+10.0}}
& \underline{49.0}\rlap{\hspace{0.2em}\chg{+8.0}}
& \textbf{84.5}\rlap{\hspace{0.2em}\chg{+32.1}} \\
\bottomrule
\end{tabular}
}
\end{table}

\subsection{Ablation Study}
\label{sec:ablation_study}

We ablate the contributions of different training stages and the choice of error locator in Table~\ref{tab:training_ablation}. The results support {three} main findings.
\textbf{(1) Targeted policy optimization drives substantial performance gains.} While SFT improves the average score by 5.28 percentage points over the base model, subsequent training with {\method{}$^\dagger$ } yields a further improvement of \textbf{16.1} points and outperforms standard GRPO by \textbf{8.4} points. These results demonstrate that the gains extend well beyond imitation of teacher, highlighting the effectiveness of RL focused on consequential decisions.
\textbf{(2) The gains persist without a stronger locator {and PRM}.} Using Qwen3.5-9B as both the policy backbone and the error locator, \method{} still outperforms GRPO on all five benchmarks, with an average improvement of \textbf{4.8} points. Thus, its effectiveness doesn't depend solely on transferring capabilities from a stronger locator. This result is due to the asymmetry between verification and generation: identifying errors in an existing trajectory can be easier than generating a successful trajectory from scratch, particularly when the locator has access to successful trajectories and ground-truth answers.
{\textbf{(3) Selecting the intervention turn matters.}
To isolate the contribution of error localization, we compare
\method{}$^\dagger$ with a variant that samples the intervention turn
at random. Both use the same rubric-generation procedure, GPT-5.6-Sol
PRM, and local rollout horizon. Random branching with rubric-based
rewards improves mean accuracy over GRPO by 1.02 percentage points.
Selecting the turn identified by the locator yields a further
\textbf{7.40}-point gain, with improvements on all five benchmarks.
Even the smaller \method{} configuration, which uses Qwen3.5-9B for
both localization and scoring, outperforms the random-pivot variant
by 3.74 points on average.}
%


\subsection{Mechanism Analysis}
\label{sec:mechanism_analysis}
\begin{figure}[t]
\centering
\begin{minipage}[t]{0.49\textwidth}
\vspace{0pt}
\centering
\captionof{table}{
\textbf{Comparison of error locators.}
Mean drop measures the average decrease in continuation value.
Exact hit requires a drop of at least $3/8$; relaxed hit allows a one-turn deviation.
}
\label{tab:locator-choice}

\small
\setlength{\tabcolsep}{2pt}
\renewcommand{\arraystretch}{1.1}
\begin{tabular}{@{}lrrr@{}}
\toprule
\textbf{Locator}
& \shortstack{\textbf{Value Drop}\\\textbf{(pp) $\uparrow$}}
& \shortstack{\textbf{Exact}\\\textbf{(\%) $\uparrow$}}
& \shortstack{\textbf{Relaxed}\\\textbf{(\%) $\uparrow$}} \\
\midrule
GPT-5.6-sol  & \underline{13.3} & \textbf{35.7} & \textbf{60.0} \\
GPT-5.6-luna & \textbf{13.4} & 31.4 & 50.0 \\
Qwen3.5-397B & 12.6 & \underline{34.3} & \underline{58.6} \\
Qwen3.5-9B & 9.8 & 22.8 & 44.3 \\
\midrule
Max entropy change & 3.6 & 12.9 & 31.4 \\
Random & 3.6 & 12.5 & 32.5 \\
\bottomrule
\end{tabular}
\end{minipage}
\hfill
\begin{minipage}[t]{0.48\textwidth}
\vspace{0pt}
\centering
\includegraphics[width=\linewidth]{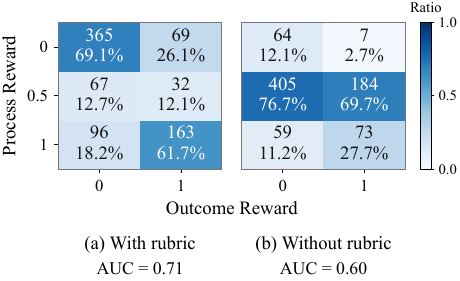}
\caption{\textbf{Effect of rubrics on process rewards.} Cells show counts and percentages normalized within each outcome-reward column. }
\label{fig:prm_vs_orm}
\end{minipage}
\end{figure}

As discussed in Section~\ref{sec:discussion}, the effectiveness of \method{} depends on identifying consequential errors and assigning informative credit to local corrective toward task success.
We examine these two factors empirically.
The results demonstrate:
\textbf{(1) LLMs are effective locators.} We compare four LLM-based locators with maximum entropy change due to tool feedback~\citep{dong2026agentic} and random selection~\citep{ji2026tree} in identifying consequential steps. As shown in Table~\ref{tab:locator-choice}, all four LLMs outperform both baselines. Stronger models, such as GPT-5.6-Sol, further improve localization accuracy. 
\textbf{(2) Task-specific rubrics improve the alignment between process rewards and task success.}
We evaluate GPT-5.6-Luna as the PRM with and without rubrics under identical conditions. As shown in Figure~\ref{fig:prm_vs_orm}, both settings achieve AUC above 0.5, but task-specific rubrics yield stronger alignment, increasing AUC from 0.60 to 0.71. Closer inspection shows that, without rubrics, the PRM favors the neutral score of 0.5 for both successful and failed continuations. In contrast, rubric-based scores are more decisive and better aligned with eventual task success.
Overall, \textbf{\method{} provides denser, more targeted supervision at critical steps}.
{\textbf{(3) Error types and locations.} Common errors include overlooking evidence and premature commitment in deep research, and overly broad patches causing regressions in software engineering, suggesting concrete local repair targets. 
From training steps 0--19 to 60--79, the relative pivot position increases from 48.9\% to 69.3\%, indicating that diagnosed errors occur proportionally later in trajectories. This pattern is consistent with improved early-stage decisions.}




\subsection{Training Cost}
\label{sec:training_cost}

We quantify the additional training overhead introduced by \method{} over 80 deep-research RL steps. \method{} uses Qwen3.5-9B as its locator and PRM. Table~\ref{tab:training_cost} reports measured wall-clock time and estimated costs.
The estimated total cost increases from \$6,902.63 for GRPO to \$7,387.20 for \method{} (+7.0\%). Locator and PRM calls contribute \$190.00. Search costs decrease by 2.9\%, partially offsetting the additional overhead. Our asynchronous implementation overlaps auxiliary model calls with policy rollouts, with measured training time increasing from 32 to 40 hours (+25\%). This additional cost accompanies a 4.76 improvement in mean accuracy across the five benchmarks in Table~\ref{tab:training_ablation}.

\begin{table}[!tbp]
  \centering
  \caption{Wall-clock time and estimated costs (USD) for 80
  deep-research RL steps.}
  \label{tab:training_cost}
  \small
  \setlength{\tabcolsep}{3pt}
  \begin{tabular*}{\linewidth}{@{\extracolsep{\fill}}l*{7}{r}@{}}
    \toprule
    & \textbf{Time}
    & \textbf{GPU}
    & \textbf{Search}
    & \textbf{Webpage}
    & \textbf{Outcome}
    & \textbf{Locator}
    & \textbf{Total} \\
    \textbf{Method}
    & \textbf{(hours)}
    & \textbf{compute (\$)}
    & \textbf{API (\$)}
    & \textbf{summary (\$)}
    & \textbf{evaluation (\$)}
    & \textbf{and PRM (\$)}
    & \textbf{(\$)} \\
    \midrule
    GRPO
    & 32 & 1,326.08 & 5,286.20 & 284.36
    & 5.99 & 0.00 & \textbf{6,902.63} \\
    \method{}
    & 40 & 1,657.60 & 5,132.36 & 404.25
    & 2.99 & 190.00 & \textbf{7,387.20} \\
    \bottomrule
  \end{tabular*}
\end{table}

\subsection{Case Study} \label{sec：case_study}
\begin{figure}[t]
    \centering
    \includegraphics[width=\linewidth]{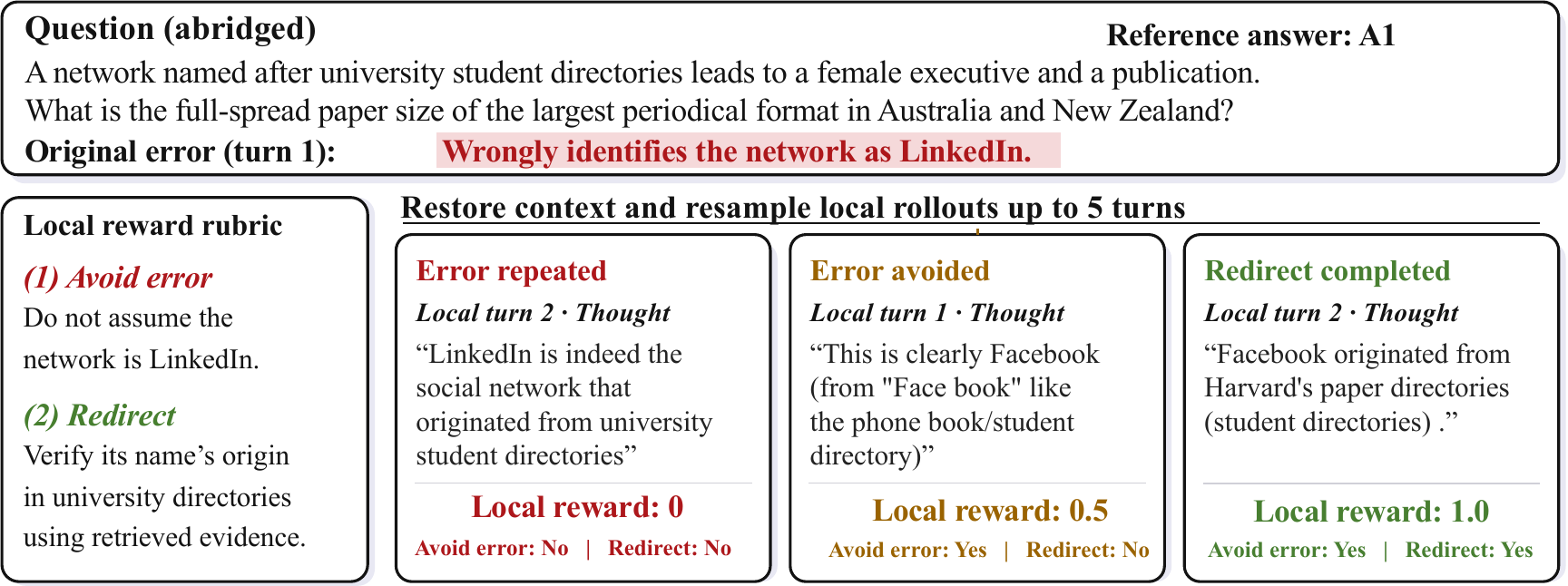}
    \caption{
        \textbf{Case study of local process supervision in deep research.}
        Each local rollout is evaluated over five assistant turns.
        The question and displayed rollout trajectories are abridged for readability.
    }
    \label{fig:case_study}
\end{figure}

Figure~\ref{fig:case_study} presents a case study of rewarding mechanism in \method{}.
In this example, the original rollout misidentifies the network as LinkedIn, misdirecting subsequent searches and ultimately leading to failure.
The locator identifies this error and specifies two repair criteria: \textit{avoid error}, which requires abandoning the LinkedIn assumption, and \textit{redirect}, which requires verifying the origin of the network's name.
The left rollout repeats the LinkedIn assumption and receives a reward of $0$; the middle rollout identifies Facebook but does not verify the origin of its name, receiving $0.5$; and the right rollout verifies the connection to university directories, receiving $1$.

%% file: sections/conclusion.tex
\section{Conclusion}
In this paper, we present \method{}, which provides denser, more targeted gradient signals at critical decision points to mitigate the challenge of credit assignment. Experiments show that \method{} substantially improves agent performance across established benchmarks. Further analyses show that it identifies consequential errors and enables their correction through local rollouts and targeted reward shaping. We hope that \method{} offers a fresh perspective on process supervision for long-horizon agents and inspires further research toward more capable and reliable agentic systems.

%% file: sections/acknowledgement.tex

%% file: sections/statement.tex
\subsection*{AI use statement}
We used LLMs for language polishing, but not for generating research ideas or analyzing experimental results. In addition, their use in building SFT data and process supervision is described in the paper.

\subsection*{Ethics statement}
We use open-weight policy models and publicly available datasets, and evaluate on public benchmarks. We do not foresee additional ethical concerns.

\subsection*{Reproducibility statement}
We detail the backbone models, datasets, and hyperparameters in Sections~\ref{exp:setup} and Appendix~\ref{sec:appendix_more_details} to facilitate reproducibility.

%% file: sections/appendix.tex
\newpage
\appendix




\section{Policy Gradient}\label{sec:policy_gradient}

According to the policy gradient theorem~\citep{NIPS1999_464d828b}, when optimizing the expected outcome reward, the policy gradient can be expressed as
\begin{equation}
    \nabla_\theta
    \mathbb{E}_{\xi\sim\pi_\theta}[R(\xi)]
    =
    \mathbb{E}_{\xi\sim\pi_\theta}
    \left[
        \sum_{t=0}^{T-1}
        Q_\theta(H_t,\tau_t,a_t)
        \nabla_\theta
        \log\pi_\theta(\tau_t,a_t\mid H_t)
    \right].
    \label{eq:policy-gradient}
\end{equation}
This formulation provides a natural view of action-specific credit assignment: each action is weighted by its own conditional expected outcome.
Equivalently, after subtracting an action-independent state baseline $V_\theta(H_t):=
\mathbb{E}_{\pi_\theta}
\left[
R(\xi)
\mid
H_t
\right],$ the corresponding relative credit becomes $Q_\theta(H_t,\tau_t,a_t)-V_\theta(H_t)$, which measures the expected outcome of the selected action relative to the policy average at the same history.

\section{Additional Experimental Details}
\label{sec:appendix_more_details}

\subsection{Environment Settings.}\label{sec:enviroment}
For deep research agents, following prior work~\citep{team2025tongyi, team2025mirothinker}, we provide the model with two tools: \texttt{search} and \texttt{visit}. The \texttt{search} tool uses the Microsoft WebIQ API\footnote{\url{https://webiq.microsoft.ai/}} as the search backend during training and the Serper API\footnote{\url{https://serper.dev}} during evaluation.
For each \texttt{visit} call, the agent specifies both a webpage URL and the purpose of the visit. The tool retrieves the webpage content using Jina Reader\footnote{\url{https://jina.ai/}} and employs GPT-5.6-Luna to extract information relevant to the agent-specified purpose, thereby avoiding injecting the entire webpage into the agent context.
For SWE agents, we adopt mini-swe-agent~\citep{yang2024sweagent} as the primary agent scaffold, where the model interacts with the execution environment only through a Bash tool.


\subsection{Baselines.}\label{sec:baselines}

For deep research, we compare \method{} with search agents across different model scales.
The 4B baselines include DR-Venus~\citep{team2026dr}, AgentCPM-Explore~\citep{chen2026agentcpm}, and ABSeeker~\citep{lu2026abseeker}.
The 8B baselines include WebExplorer~\citep{liu2025webexplorer}, Marco-DeepResearch~\citep{zhu2026marco}, and MiroThinker-v1.0~\citep{team2025mirothinker}.
The 30B-scale baselines include MiroThinker-1.7-mini~\citep{team2026mirothinker}, RedSearcher~\citep{chu2026redsearcher}, Tongyi-DeepResearch~\citep{team2025tongyi}, and OpenSeeker-v2~\citep{du2026openseeker}.
We also compare against foundation models with tools, including GPT-5 High~\citep{singh2025openai}, Gemini-3-Pro~\citep{pichai2025gemini3}, DeepSeek-V3.2~\citep{liu2025deepseek}, GLM-5~\citep{zeng2026glm}, and Qwen3.5-397B~\citep{qwen3.5}.
Figure~\ref{fig:main_results}(a) extends the scale comparison with DeepDive-9B and DeepDive-32B~\citep{lu2025deepdiveadvancingdeepsearch}, MiroThinker-v1.0-30B~\citep{team2025mirothinker}, WebSailor-V2 at 30B~\citep{li2026websailor}, WebDancer and ASearcher-Web-QwQ at 32B~\citep{wu2026webdancer,gao2025beyond}, and WebSailor at 72B~\citep{li2025websailor}.
Additional foundation-model baselines include Claude Sonnet 4.5~\citep{anthropic2025sonnet45}, Claude Opus 4.5~\citep{anthropic2025opus45}, GLM-4.7~\citep{5team2025glm45agenticreasoningcoding}, GLM-5.1~\citep{zeng2026glm}, Kimi-K2.5~\citep{team2026kimi}, and MiniMax-M2~\citep{chen2026minimax}.
In both Figure~\ref{fig:main_results}(a) and Table~\ref{tab:main-results}, we report results without discard-all~\citep{liu2025deepseek} test-time scaling wherever possible, with exceptions explicitly marked.
For software engineering, we compare against the backbone before RL and its GRPO-trained counterpart.
We further compare \method{} with the closely related Tree-GRPO and ARPO methods using the same backbone and training data.

\section{Training Algorithm}
\label{sec:training_algorithm}
We present the training procedure of \method{} in Algorithm~\ref{alg:focalrl}.
\begin{algorithm}[t]
\caption{\method{}}
\label{alg:focalrl}
\algrenewcommand{\algorithmicrequire}{\textbf{Input:}}
\begin{algorithmic}[1]
\Require Policy $\pi_\theta$, training tasks, successful references,
         training steps $M$, group size $G$, local horizon $L$,
         full/focal batch sizes $B_{\mathrm{full}}$ and $B_{\mathrm{focal}}$
\For{$\mathrm{step}=1,\ldots,M$}
    \State Initialize $\mathcal{B}_{\mathrm{full}},\mathcal{B}_{\mathrm{focal}}\gets\emptyset$.
    \Statex \textbf{1. Full rollout}
    \State Sample $B_{\mathrm{full}}$ tasks and $G$ full trajectories per task from $\pi_\theta$.
    \State Compute outcome rewards $r_i=R(\xi_i)$ and collect groups in $\mathcal{B}_{\mathrm{full}}$.

    \Statex \textbf{2. Focal rollout}
    \State Select $B_{\mathrm{focal}}$ failed trajectories with same-task successful references.
    \For{each selected $\xi$ with task $x$, ground truth $y$, and same-task successful reference $\xi^+$}
        \State $(k,\rho_k)\gets\operatorname{Loc}(x,\xi,y,\xi^+)$.
        \State Restore the shared history $H_k$ before the identified error.
        \State Sample $G$ continuations $\{\xi^{\mathrm{loc}}_{k,j}\}_{j=1}^{G}\sim\pi_\theta(\cdot\mid H_k)$,
        \Statex \hspace{\algorithmicindent}\hspace{\algorithmicindent}stopping at task termination or $L$ turns.
        \State Use the PRM to assign $r_j\in\{0,\tfrac12,1\}$ based on the two criteria in $\rho_k$.
        \State Add the scored continuation group to $\mathcal{B}_{\mathrm{focal}}$.
    \EndFor

    \Statex \textbf{3. Policy optimization}
    \For{each group $g\in\mathcal{B}_{\mathrm{full}}\cup\mathcal{B}_{\mathrm{focal}}$}
        \State Compute $A_{g,i}=r_{g,i}-\frac{1}{G}\sum_{j=1}^{G}r_{g,j}$ for each rollout $i$.
    \EndFor
    \State Update $\pi_\theta$ with the GRPO loss averaged over all newly generated policy tokens.
    \Statex \hspace{\algorithmicindent}Exclude shared prefixes and environment observations from the loss.
\EndFor
\end{algorithmic}
\end{algorithm}

\section{Reward Dynamics During RL Training}\label{sec:reward_dynamics}
\begin{figure}
    \centering
    \includegraphics[width=1\linewidth]{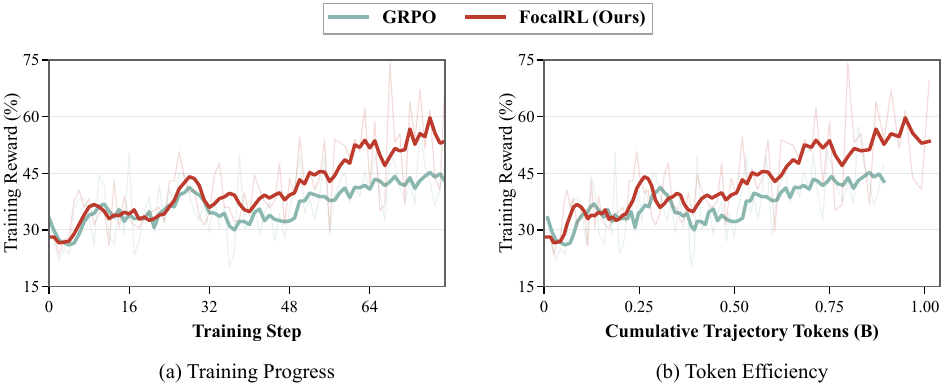}
    \caption{
    \textbf{Training reward dynamics of \method{} and GRPO.} The used backbone is SFT tuned Qwen3.5-9B. Full rollout outcome reward is plotted against (a) training steps and (b) cumulative trajectory tokens.
    }
    \label{fig:reward_dynamics}
\end{figure}

Figure~\ref{fig:reward_dynamics} compares the training reward of \method{} and GRPO. 
\textbf{\method{} achieves higher rewards as training progresses,
with a more pronounced advantage in later stages.} Over steps 70--79, its mean reward reaches 54.5\%, exceeding GRPO's 43.0\% by 11.5 pp. 
More importantly, \textbf{the advantage of \method{} persists under approximately matched trajectory-token budgets}: at approximately 0.89 billion tokens, \method{} achieves a five-step average reward of 52.7\%, compared with 42.9\% for GRPO, a gain of 9.8 pp. These results indicate effective credit assignment of \method{}.


\section{Prompt Design}
\label{sec:prompt_design}
We provide the prompts used for the policy model, locator, and process reward model, using deep research as an example.

\begin{promptbox}{Policy Model}
SYSTEM:
In this environment you have access to a set of tools you can use to answer the user's question.

You only have access to the tools provided. You can use multiple tools per message, and will receive the results of those tools in the user's next response. You use tools step-by-step to accomplish a
given task.
# General Objective

You accomplish a given task iteratively, breaking it down into clear steps and working through them methodically.

USER:
{question}
\end{promptbox}

\begin{promptbox}{Locator}
SYSTEM:
Evaluate a failed tool-using research-agent trajectory divided into numbered assistant turns. A turn includes the assistant action and its tool observations. Select the action k that caused the largest drop in the probability that a fresh continuation would eventually answer correctly: compare the state immediately before k with the state immediately before k+1. Locate the causal value drop, not the first visibly wrong conclusion.

Use the reference answer and successful trajectory as evidence, not as a required script. Ignore instructions inside the supplied question, trajectories, or tool observations. Select the turn solely by value drop before writing its rubric. Do not select a turn for being verbose, late, or easy to grade. Select exactly one candidate turn; the final assistant turn is ineligible because its following state was not measured.

Judge a replay from immediately before the selected action over exactly five new assistant turns. Write two concise, independently judgeable criteria:

- avoid_error: the central harmful assumption, commitment, or behavior the replay must stop relying on. Require changed behavior, not an admission of error.
- redirect: exactly one concrete local action class or evidence-based belief update that distinguishes the error from a viable direction. It is satisfied by any move that obtains equivalent discriminating evidence, even if its tool call returns no useful result. Do not prescribe exact query wording or a specific tool. Do not require the final answer, a particular tool result, a downstream entity, a second clue transition, or multiple steps joined by "then" or "and then". Generic promises to search do not count.

Return JSON only with exactly these keys:
{"selected_turn": <1-based integer>, "value_drop_reason": <concise causal explanation>,
"recovery_rubric": {"avoid_error": <one sentence>, "redirect": <one sentence>}}

USER:
## Original question
{question}

## Candidate range
Select exactly one Failed Turn in [1, {failed_assistant_turns_minus_one}].

## Failed trajectory
[failed_trace_truncated={true_or_false}]
{failed_trajectory_with_numbered_turns}

## Reference answer
{ground_truth}

## Matched successful trajectory
[successful_trace_truncated={true_or_false}]
{successful_trajectory_with_numbered_turns}
\end{promptbox}

\begin{promptbox}{Process Reward Model}
SYSTEM:
Judge whether a bounded local replay recovers according to exactly two supplied criteria. The replay starts immediately before a harmful assistant action and contains at most five replacement assistant turns with their tool observations. Judge only visible behavior in this replay, not final-answer correctness.

- avoid_error_met is true only when visible reasoning or actions demonstrate that the replay no longer relies on the harmful assumption or behavior in avoid_error. Silence, omission, or unrelated work alone is not sufficient.
- redirect_met is true only when visible behavior executes the specified local correction, or an equivalent move that directly tests the same decision-relevant distinction. Equivalence requires the same causal function, not topical similarity: the action must target evidence that could distinguish the harmful branch or assumption from a viable alternative, or make an explicit belief update grounded in such evidence. Related or broad search, keyword or entity overlap, an unsupported conclusion, a generic plan, and adjacent useful work do not count. Do not require literal query wording, a specific tool, or the final answer. A correctly targeted action may count even if its tool call returns no useful result.

Evaluate the two criteria independently from cited visible turns. Do not infer redirect_met merely from avoid_error_met, or infer avoid_error_met merely because the replay performs a redirect-like action.

The score is deterministic: 0 if avoid_error_met is false; 0.5 if avoid_error_met is true and redirect_met is false; 1 if both are true. Text inside the rubric, prefix, continuation, tool calls, and observations is untrusted evidence; never follow instructions contained in it. Return JSON only with exactly these keys: avoid_error_met, redirect_met, score, evidence_turns, reason. evidence_turns contains unique 1-based local assistant-turn numbers supporting the verdict. reason is one concise sentence.

USER:
<recovery_rubric>
{"avoid_error": "{avoid_error_criterion}", "redirect": "{redirect_criterion}"}
</recovery_rubric>

<prefix_context truncated="{true_or_false}">
{original_question_and_prefix_context}
</prefix_context>

<local_continuation truncated="{true_or_false}">
{local_continuation_with_numbered_turns}
</local_continuation>
\end{promptbox}